\documentclass[a4paper,twoside]{article}

\usepackage{epsfig}
\usepackage{subcaption}
\usepackage{calc}
\usepackage{amssymb}
\usepackage{amstext}
\usepackage{amsmath}
\usepackage{amsthm}
\usepackage{multicol}

\usepackage{fontspec}
\usepackage{apalike}
\usepackage{algorithm2e}
\usepackage[bottom]{footmisc}
\usepackage{SCITEPRESS}     

\usepackage{adjustbox}
\usepackage{graphicx}
\usepackage{hhline}

\usepackage{booktabs}

\begin{document}

\title{Off-the-Shelf CLIP and DINOv2 Embeddings for \\ Ocular Age and Gender Estimation}


\author{\authorname{Mahmoud Alibrahim, Kevin Hernandez-Diaz\orcidAuthor{0000-0002-9696-7843}, Fernando Alonso-Fernandez\orcidAuthor{0000-0002-1400-346X}}
\affiliation{School of Information Technology, Halmstad University, Sweden}
\email{mahali23@student.hh.se, kevin.hernandez-diaz@hh.se, feralo@hh.se}
}

\keywords{Soft Biometrics, Ocular Biometrics, Gender Estimation, Age Estimation, Foundation Models, CLIP, DINOv2.}

\abstract{
Estimating age and gender from the ocular region is challenging due to the limited facial information available. 
This paper investigates the use of general-purpose foundation models for ocular soft-biometric estimation without task-specific adaptation of the feature extractors. 
We evaluate frozen visual embeddings from CLIP and DINOv2 using four downstream classification methods: LinearSVC, five-shot SVM, five-shot cosine similarity, and cosine similarity to class-mean embeddings computed from the full training set. 
Experiments are conducted on 22,598 ocular images extracted from 11,299 face images of the Adience database, following its predefined five-fold protocol. 
LinearSVC achieves the highest accuracies, reaching 75.21\% for gender and 43.04\% for age-group classification with DINOv2. Mean-vector cosine similarity performs relatively close to LinearSVC for gender without requiring classifier training, whereas age estimation is considerably more challenging. 
Although CLIP and DINOv2 achieve similar overall accuracies, DINOv2 achieves a higher macro age accuracy (38.96\% vs 34.05\%), indicating different performance patterns across age groups. 
These findings demonstrate the potential of off-the-shelf foundation model representations for ocular soft-biometric estimation while highlighting the importance of per-class evaluation.
}

\onecolumn \maketitle \normalsize \setcounter{footnote}{0} \vfill

\section{INTRODUCTION}
\label{sec:intro}

Soft-biometric attributes, such as age and gender, can complement biometric recognition and support subject filtering, forensic investigations, and other attribute-dependent applications \cite{[Dantcheva16softbio],Becerra2019airFaceSoftbioForensicSurveillSurvey}. 
Their estimation is generally done with full-face images, which contain abundant demographic information. 
However, complete facial imagery may be unavailable due to facial masks or other forms of occlusion, pose, or acquisition constraints. 
The ocular or periocular region offers an alternative in such conditions \cite{sharma23cviu_periocular_masks_survey,Alonso24computers_periSOA,2026_alonsoECCVws_periocular_softbio_soa}.
Nevertheless, estimating demographic attributes from this restricted area is challenging because many facial cues are absent.

Based on previous studies \cite{2026_alonsoECCVws_periocular_softbio_soa}, gender classification is expected to achieve higher accuracy than exact age-group classification. Besides involving a larger number of classes, age estimation is particularly challenging due to the continuous nature of ageing, the similarities between neighbouring age groups, and the influence of biological, genetic, lifestyle, and environmental factors on apparent age.
However, unlike gender, age has an intrinsic ordinal structure, meaning that errors between neighbouring age groups may be less critical. This motivates the use of the 1-off accuracy criterion \cite{ref16}, which considers a prediction successful if it falls within immediately adjacent groups.
Furthermore, some applications may only require determining whether an individual is above or below a predefined age threshold, not demanding exact age or age-group estimation.

\begin{figure*}[ht]
\centering
\includegraphics[width=0.8\textwidth]{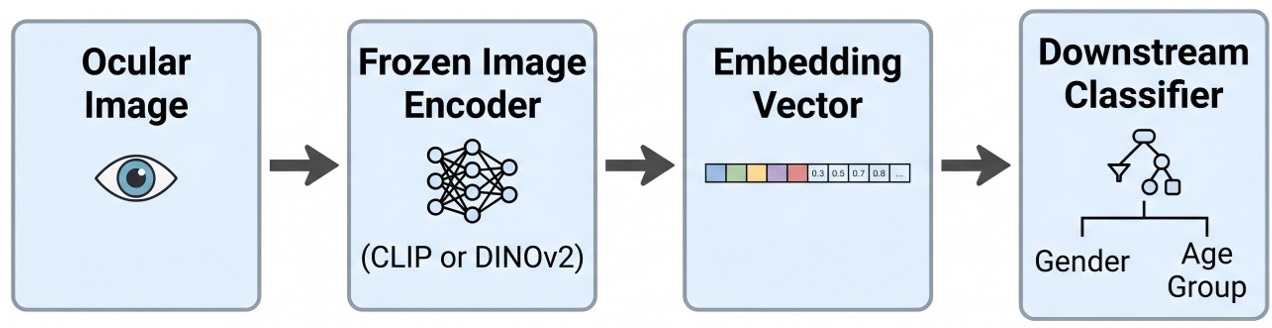}
\caption{Visual ocular embedding extraction and soft biometrics classification pipeline.}
\label{fig:system}
\end{figure*}

In this paper, we study ocular age and gender estimation using the Adience benchmark \cite{ref16}, which contains smartphone images acquired under unconstrained conditions. 
Previous studies on this database have explored handcrafted descriptors, conventional Convolutional Networks (CNNs), and networks pre-trained for face recognition \cite{[Rattani17_AgeOcularIJCB],[Bhattacharyya19scGenderFacialRegionsGA],ref4,2023_GhrbanJCSSP_gender_face_eyes}. 
More recently, foundation models, particularly Vision-Language Models (VLMs), have attracted considerable attention in biometrics due to their ability to provide transferable representations learned from large-scale, general-purpose image data \cite{2025_OtroshiTIFS_Foundation_Models_Biometrics_Survey}. 
However, most foundation model approaches still focus on soft-attribute estimation from full-face images \cite{2024_HassanpourICIP_ChatGPTBiometrics,2024_DeAndresACCESS_ChatGPT_Face_Biometrics,2025_SonyRoss_Benchmarking_FMs_Biometrics,2026_NarayanPatelTBIOM_FaceXBench_LLMs}, while their use for ocular age and gender remains scarce.

We investigate two foundation models with different pre-training strategies: 
CLIP \cite{ref5}, which learns visual representations through image-text supervision, 
and DINOv2 \cite{ref6}, which relies on self-supervised visual learning. 
Rather than adapting the models to the ocular domain, we use their image encoders off-the-shelf, without tuning or task-specific feature learning (Figure~\ref{fig:system}). 
Only visual embeddings are employed, allowing to examine whether information learned from general imagery is sufficient for ocular soft-biometrics.

Our evaluation considers four downstream classification methods with different training requirements. 
LinearSVC uses all available labelled training samples to train a linear Support Vector Machine (SVM), while two five-shot approaches employ only five examples per class, using either SVM classification or cosine similarity to class prototypes. 
A fourth method, MeanVec CS, uses class prototypes computed from all training samples without training a classifier. 
Experiments follow the five predefined Adience folds, using individual ocular images for binary gender and eight-group age classification.

The results show that LinearSVC achieves the highest accuracy for both tasks, while MeanVec CS remains relatively competitive for gender without classifier training. 
CLIP and DINOv2 obtain similar overall accuracies, but differ considerably in their performance across age groups. 
We further analyse per-group accuracy, class imbalance, fold-to-fold variability, and age-group confusions to identify the strengths and limitations of these general-purpose representations. 
The study thus provides a baseline for ocular soft-biometric estimation using frozen, general-purpose visual representations.
%

The remainder of this paper is organised as follows. Section 2 describes the foundation models used for feature extraction and the downstream classification methods. Section 3 introduces the database, ocular image preprocessing, and experimental protocol. Section 4 presents and discusses the experimental results, including overall and per-group accuracies, age-group confusion analysis, and a comparison with previous works. Finally, Section 5 summarises the main findings and provides potential directions for future research.

\begin{figure*}[t]
\centering
\includegraphics[width=0.85\textwidth]{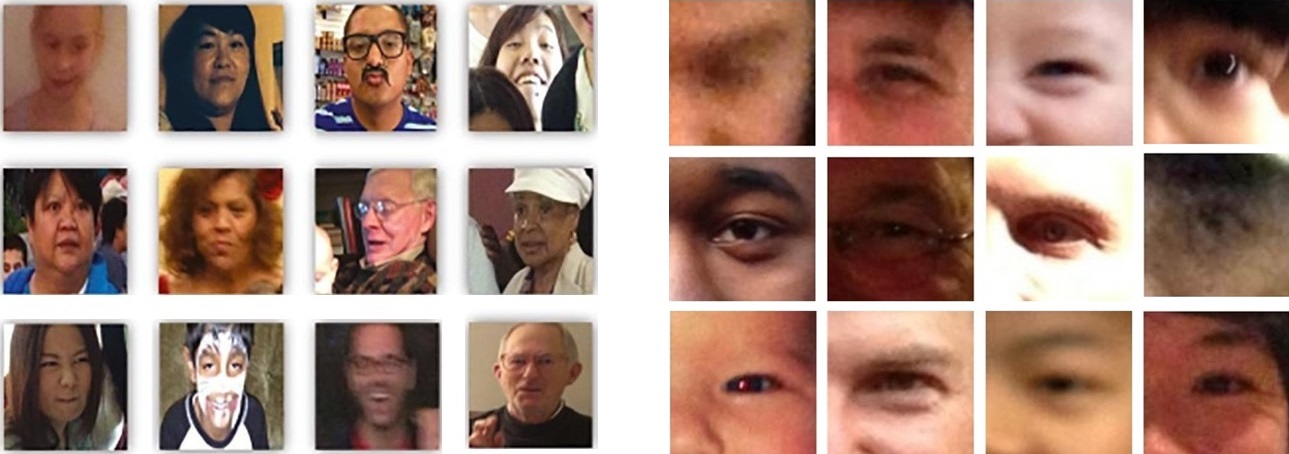}
\caption{Left: Example face images from the Adience benchmark \cite{ref16}, illustrating
the range of poses, illumination conditions, and age groups present in the dataset. Right: Example ocular crops used as input to the benchmarking pipeline in this work.}
\label{fig:adience_images}
\end{figure*}

\section{METHOD}
\label{sec:networks}

\subsection{Feature Extraction}
\label{sec:feature}

CLIP (Contrastive Language–Image Pretraining) is a vision-language model introduced by \cite{ref5}. It consists of two main components: an image encoder and a text encoder. 
During training, CLIP learns to align images and text descriptions in a shared embedding space. The model is trained on large-scale image-text pairs using a contrastive learning objective, in which matching image-text pairs are pulled closer together via cosine similarities, and non-matching pairs are pushed apart. 
This enables CLIP to learn visual representations that are connected to natural language concepts.
Although CLIP is a vision-language model, we use only the image encoder to obtain a visual embedding of the input image.

DINOv2 is a vision-only foundation model based on the Vision Transformer architecture
and trained via self-supervised learning \cite{ref6}. 
Unlike CLIP, it does not rely on paired image-text data. Instead, it learns semantic visual features directly from images by comparing different views or transformations of the same data. 
This approach allows DINOv2 to produce general-purpose visual representations that transfer well to various image- and pixel-level tasks without requiring manual annotations during training.

Instead of training a task-specific feature extractor, CLIP and DINOv2 were used off-the-shelf as frozen image encoders, in particular
%
CLIP with ViT-B/32 and DINOv2 with ViT-B/14 backbone (Table~\ref{tab:embedding_dim}).
The pre-trained CLIP ViT-B/32 model was loaded using the official OpenAI CLIP library, while DINOv2 ViT-B/14 was loaded using PyTorch Hub.
Ocular images are passed through the models to obtain a visual embedding, which is then L2-normalised and used as input to downstream classifiers.
This setup provides a direct comparison between a vision-language model trained with image-text supervision (CLIP) and a vision-only model trained via self-supervision (DINOv2).
It also reduces the cost of training large foundation models in a domain with data scarcity, and allows to assess whether the embeddings produced by CLIP and DINOv2 already contain enough information for ocular soft-biometric classification.

\begin{table}[t]
\centering
\caption{Characteristics of the evaluated image encoders.}
\label{tab:embedding_dim}
\small
\begin{tabular}{llcc}
\hline
 &  & Embedding & Image \\
Encoder & Variant & Dimensionality &  Size \\
\hline
CLIP   & ViT-B/32 & 512 & 224$\times$224 \\
DINOv2 & ViT-B/14 & 768 & 224$\times$224 \\
\hline
\end{tabular}
\end{table}

\begin{table*}[t]
\centering
\caption{Distribution of ocular images across age groups,
gender, and the five predefined folds.
Each face image contributes two ocular images,
corresponding to the left and right eyes.}
\label{tab:db-breakdown}
\small
\setlength{\tabcolsep}{4pt}

\resizebox{0.83\textwidth}{!}{%
\begin{tabular}{l*{4}{ccc|}}
\toprule
 & \multicolumn{3}{c}{\textbf{0-2}}
 & \multicolumn{3}{c}{\textbf{4-6}}
 & \multicolumn{3}{c}{\textbf{8-13}}
 & \multicolumn{3}{c}{\textbf{15-20}} \\
\cmidrule(lr){2-4}
\cmidrule(lr){5-7}
\cmidrule(lr){8-10}
\cmidrule(lr){11-13}
\textbf{Fold}
 & F & M & Total
 & F & M & Total
 & F & M & Total
 & F & M & Total \\
\midrule
1 & 404 & 376 & 780
  & 452 & 260 & 712
  & 244 & 80  & 324
  & 164 & 56  & 220 \\
2 & 0   & 2   & 2
  & 504 & 164 & 668
  & 678 & 390 & 1068
  & 228 & 502 & 730 \\
3 & 328 & 554 & 882
  & 186 & 330 & 516
  & 576 & 114 & 690
  & 228 & 92  & 320 \\
4 & 6   & 96  & 102
  & 326 & 66  & 392
  & 196 & 614 & 810
  & 394 & 234 & 628 \\
5 & 230 & 10  & 240
  & 302 & 502 & 804
  & 196 & 242 & 438
  & 202 & 90  & 292 \\
\midrule
Total
  & 968 & 1038 & 2006
  & 1770 & 1322 & 3092
  & 1890 & 1440 & 3330
  & 1216 & 974  & 2190 \\

  &  &  & (8.9\%)
  &  &  & (13.7\%)
  &  &  & (14.7\%)
  &  &  & (9.7\%) \\
  
\bottomrule
\end{tabular}%
}

\vspace{3mm}

\resizebox{0.83\textwidth}{!}{%
\begin{tabular}{l*{4}{ccc|}}
\toprule
 & \multicolumn{3}{c}{\textbf{25-32}}
 & \multicolumn{3}{c}{\textbf{38-43}}
 & \multicolumn{3}{c}{\textbf{48-53}}
 & \multicolumn{3}{c}{\textbf{60-99}} \\
\cmidrule(lr){2-4}
\cmidrule(lr){5-7}
\cmidrule(lr){8-10}
\cmidrule(lr){11-13}
\textbf{Fold}
 & F & M & Total
 & F & M & Total
 & F & M & Total
 & F & M & Total \\
\midrule
1 & 956 & 1292 & 2248
  & 324 & 478 & 802
  & 116 & 206 & 322
  & 94  & 82  & 176 \\
2 & 408 & 456 & 864
  & 258 & 358 & 616
  & 74  & 100 & 174
  & 98  & 90  & 188 \\
3 & 634 & 390 & 1024
  & 178 & 234 & 412
  & 108 & 44  & 152
  & 104 & 146 & 250 \\
4 & 858 & 402 & 1260
  & 290 & 382 & 672
  & 76  & 64  & 140
  & 108 & 50  & 158 \\
5 & 628 & 572 & 1200
  & 376 & 278 & 654
  & 180 & 134 & 314
  & 180 & 174 & 354 \\
\midrule
Total
  & 3484 & 3112 & 6596
  & 1426 & 1730 & 3156
  & 554  & 548  & 1102
  & 584  & 542  & 1126 \\

  &  &  & (29.2\%)
  &  &  & (14.0\%)
  &  &  & (4.9\%)
  &  &  & (5.0\%) \\
  
\bottomrule
\end{tabular}%
}

\vspace{3mm}

\resizebox{0.31\textwidth}{!}{%
\begin{tabular}{lccc}
\toprule
 & \multicolumn{3}{c}{\textbf{Overall}}\\
 \cmidrule(lr){2-4}
\textbf{Fold} & Female & Male & Total \\
\midrule
1 & 2754 & 2830 & 5584 \\
2 & 2248 & 2062 & 4310 \\
3 & 2342 & 1904 & 4246 \\
4 & 2254 & 1908 & 4162 \\
5 & 2294 & 2002 & 4296 \\
\midrule
Total & 11892 & 10706 & 22598 \\

 & (52.6\%) & (47.4\%) & \\
\bottomrule
\end{tabular}
}

\end{table*}

\subsection{Classification}
\label{sec:feature}

We use LinearSVC from scikit-learn as the main classifier \cite{ref15}. LinearSVC is 
an implementation of a Support Vector Machine (SVM) with linear kernel \cite{ref11}.
For multi-class classification, LinearSVC uses a one-vs-rest strategy, where one classifier is trained for each class.
The LinearSVC classifier was configured with a regularisation parameter of \(C=1.0\) and a maximum of 10,000 iterations, without class weighting.

Few-shot learning studies classification when only a small, limited number of labelled examples are available. 
In this work, five-shot classification uses five randomly selected labelled samples per class from the training set, which are used to compute class prototypes by averaging them.
%
%
%
This is related to Prototypical Networks, in which each class is represented by the mean embedding of its support set of training samples \cite{ref12}.
A test sample is then assigned to the class which is the closest according to cosine similarity (5-Shot CS).
%
%
To reduce the effect of a single random support-set selection, the five-shot experiments are repeated across ten runs, and performance is summarised across the runs.
In addition to five-shot cosine similarity, we also evaluate five-shot SVM classification (5-Shot SVM), in which an SVM is trained using the selected five support samples per class. This makes it possible to compare a similarity-based few-shot method with a lightweight supervised classifier trained under the same limited-data condition.

Finally, we also use mean-vector cosine similarity (MeanVec CS) as a classification method. 
Instead of selecting only five support samples per class, it computes a class-specific mean embedding vector from all available training data, allowing to investigate the effect of increasing the number of support samples with the same classification rule.
Test samples are then compared to the class mean vectors, assigning the class whose mean vector yields the highest cosine similarity. 
Compared to LinearSVC, this provides an inexpensive baseline in the same embedding space without learning a decision boundary.

\begin{figure*}[t]
\centering
\includegraphics[width=0.99\textwidth]{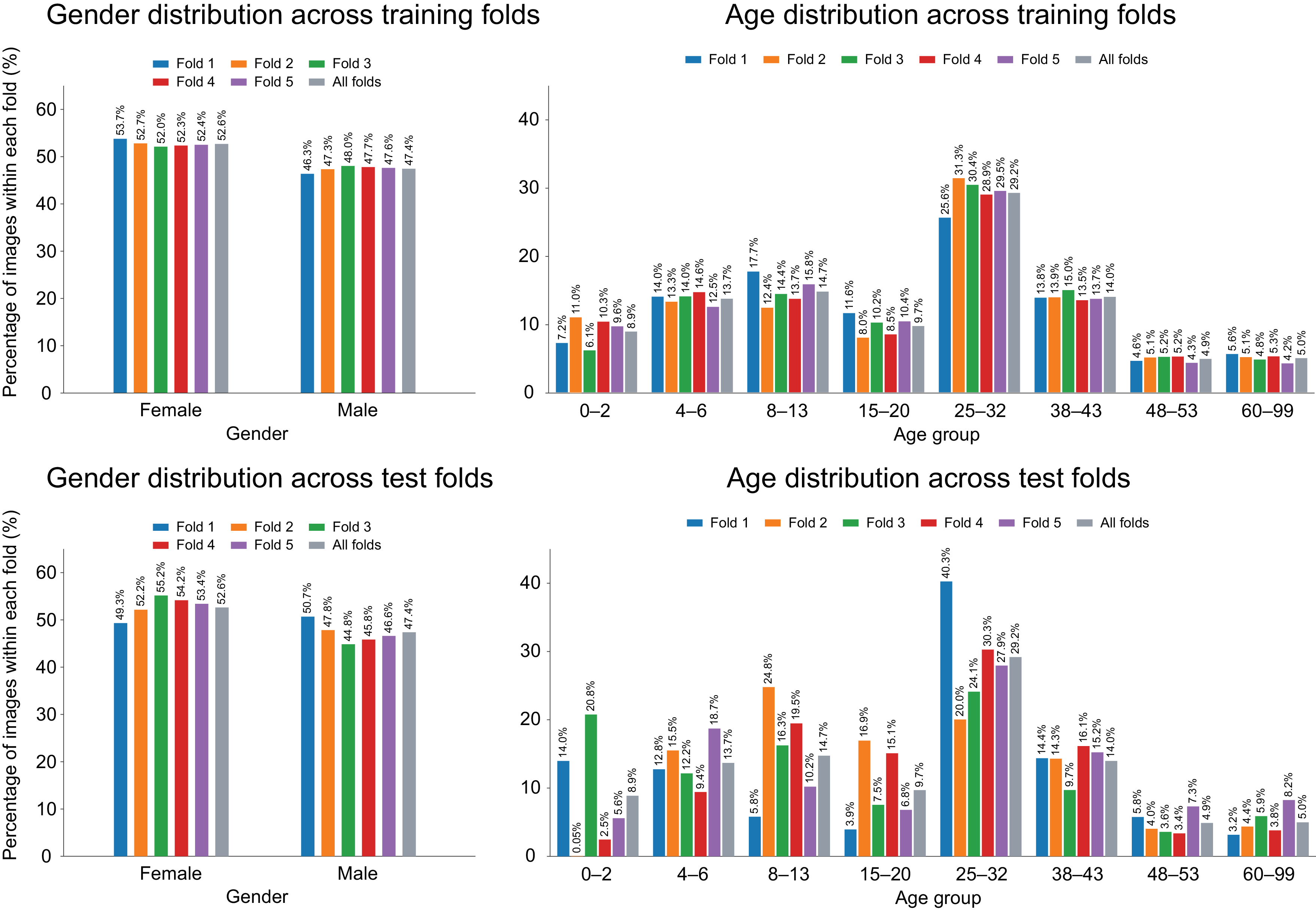}
\caption{Distribution of the Adience age and gender groups across folds in the training and test sets. Percentages are computed relative to the total number of images in each fold.}
\label{fig:adience_group_distribution}
\end{figure*}

\section{DATABASE AND PROTOCOL}
\label{sec:exp_framework}


The dataset used is the Adience benchmark \cite{ref16}, which was designed
for age and gender classification under unconstrained conditions. It consists of Flickr images uploaded automatically with smartphones, making it a challenging in-the-wild dataset with high variability in pose, lighting, expression, and background. 
Some examples are shown in Figure~\ref{fig:adience_images}.
Ocular images contain substantially less contextual information than the
full face. Demographic cues related to age and gender are visible primarily through
features such as skin texture, wrinkles, brow shape, and the structure of the eye
region. However, global facial features such as jaw shape, hairstyle, and overall
facial proportions are absent, making the classification task more challenging.

The downloaded dataset includes 26,580 images from 2,284 subjects. To simulate
selfie-like captures, we use the split of \cite{ref4}, in which images without a frontal pose were removed, resulting in 11,299 images (5,946 females and 5,353 males). 
These images were then rotated with respect to the axis passing through the eyes and resized to an inter-eye distance of 105 pixels (the database average) using the facial landmarks extracted with the MTCNN detector \cite{ref17}. 
Then, from each face image, two 105$\times$105 ocular crops centred on the left and right eyes are extracted and further resized to the input size of the image encoders.
Left eye crops are also horizontally flipped to enforce a common canonical orientation, as seen in
Figure~\ref{fig:adience_images}.
%


The Adience benchmark specifies a five-fold cross-validation protocol, with splits
pre-selected so that images from the same Flickr album do not appear in both the
training and test sets of the same fold. 
%
%
For each test fold, the remaining four folds provide the training samples or class prototypes, depending on the classification method.
Results are reported as mean accuracy and standard deviation over the five folds.
Gender classification is treated as a binary task, whereas age prediction is formulated as an eight-class classification task based on the defined age groups.

The breakdown of ocular images into the different classes is given in Table~\ref{tab:db-breakdown}, while their distribution across training and test folds is shown in Figure~\ref{fig:adience_group_distribution}.
Gender is annotated as a binary label, male or female. Age is annotated using the
predefined Adience age-group protocol: 0–2, 4–6, 8–13, 15–20, 25–32, 38–43,
48–53, and 60–99.
Gender is relatively balanced overall, with a slight predominance of female images (52.6\% vs 47.4\%), although this balance varies across age groups, particularly among younger groups and individual folds. 
Age distribution is more uneven, with the 25–32 group accounting for 29.2\% of all images, while the 48–53 and 60–99 groups represent only 4.9\% and 5.0\%, respectively.
As shown in the figure, class distributions are relatively consistent across training folds, but vary considerably across test folds, particularly for age. 
For example, the 0-2 group is almost absent in test Fold 2 (0.05\%), but accounts for 20.8\% of test Fold 3, while gender proportions remain comparatively more stable.
These imbalances should be considered when interpreting classification performance, since overall accuracy may be influenced by both class prevalence and differences in test-fold composition.
%

\begin{table*}[t]
\centering
\caption{Overall accuracy (\%) for gender and age classification.
%
Results are reported as mean accuracy and standard deviation
over the five predefined test folds.
%
Bold indicates the best accuracy with CLIP and DINOv2 per task.
}
\label{tab:results_all_methods}
\small
\resizebox{.83\textwidth}{!}{%
\begin{tabular}{lccccc}
\hline

\textbf{} & \textbf{Training } & \textbf{} & \textbf{} & \textbf{} & \textbf{} \\

\textbf{Method} & \textbf{ Samples} & \textbf{Classification} & \textbf{Embedding} & \textbf{Gender} & \textbf{Age} \\
\hline

LinearSVC  & All & SVM  & CLIP   & \textbf{75.15} $\pm$ 2.88 & \textbf{42.32} $\pm$ 5.79 \\
  &  &  & DINOv2 & \textbf{75.21} $\pm$ 1.83 & \textbf{43.04} $\pm$ 4.29 \\
\hline

MeanVec CS & All & Cosine & CLIP   & 71.61 $\pm$ 4.02 & 32.23 $\pm$ 2.45 \\
  &  &  & DINOv2 & 72.87 $\pm$ 4.20 & 36.97 $\pm$ 5.83 \\
\hline

5-Shot SVM & 5 & SVM & CLIP   & 61.87 $\pm$ 2.90 & 25.03 $\pm$ 1.41 \\
 &  &  & DINOv2 & 63.83 $\pm$ 1.38 & 29.05 $\pm$ 3.83 \\
\hline

5-Shot CS  & 5 & Cosine & CLIP   & 62.84 $\pm$ 2.44 & 25.41 $\pm$ 1.77 \\
  &  &  & DINOv2 & 64.37 $\pm$ 1.16 & 30.18 $\pm$ 3.46 \\
\hline

\end{tabular}
}
\end{table*}

\begin{figure*}[t]
\centering

\includegraphics[width=0.98\textwidth]{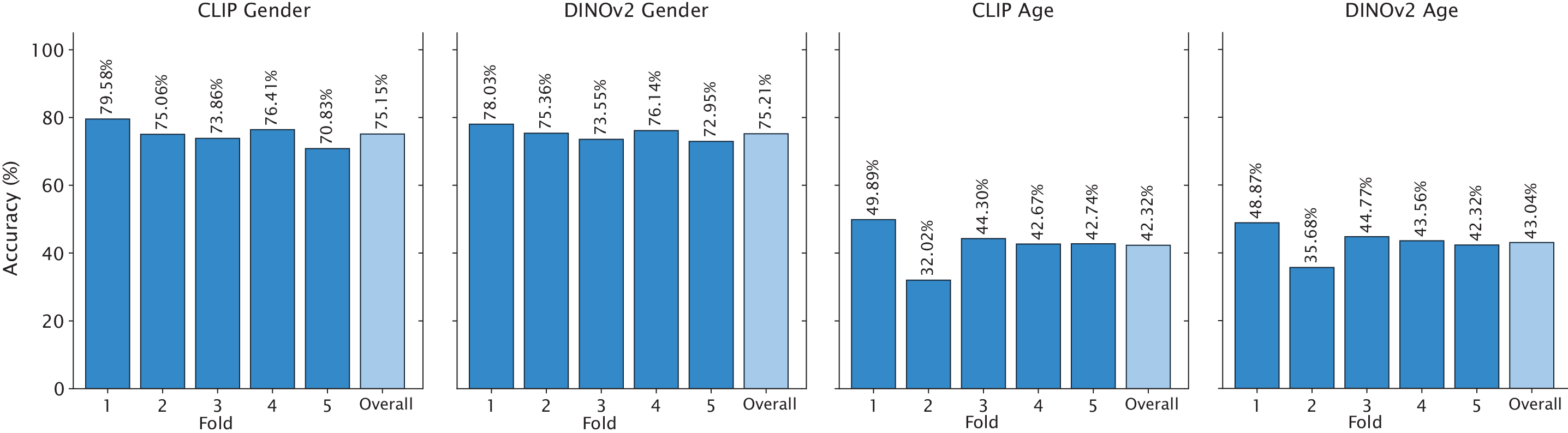}
\caption{Accuracy (\%) for gender and age LinearSVC classification across the five predefined test folds using CLIP and DINOv2 embeddings. Overall denotes the mean accuracy across folds (shown in Table~\ref{tab:results_all_methods}).}
\label{fig:fold_accuracies}
\end{figure*}

\section{RESULTS}
\label{sec:results}

\subsection{Overall Accuracy}
\label{sec:results-overall}

Table~\ref{tab:results_all_methods} reports the mean accuracy and standard deviation across the five predefined test folds for CLIP and DINOv2 embeddings combined with the four downstream classification methods.
LinearSVC consistently achieves the highest accuracy for both tasks, reaching 75.21\% for gender and 43.04\% for age with DINOv2 embeddings. MeanVec CS ranks second, while the two five-shot methods give substantially lower accuracies, with five-shot cosine similarity slightly outperforming five-shot SVM in all cases.
Interestingly, age estimation accuracy drops considerably when moving away from LinearSVC, even with MeanVec CS (from 42-43\% to 32-37\%). 
Gender classification is less affected when replacing LinearSVC with MeanVec CS, which performs only 2-4\% worse than LinearSVC.
This is particularly relevant since MeanVec CS requires no classifier training, relying instead on class-mean embeddings computed from labelled training samples.

DINOv2 consistently gives higher mean accuracies than CLIP, although differences with LinearSVC are marginal (below 1\% for both tasks). 
DINOv2 also exhibits lower fold-to-fold variability with LinearSVC for both tasks.
Overall, gender classification achieves considerably higher accuracy than age estimation, although the tasks involve different numbers of classes (two versus eight).

Given its superior performance, LinearSVC is selected for all subsequent analyses in the rest of the paper.
Figure~\ref{fig:fold_accuracies} shows the accuracy obtained with this classifier across the five test folds, together with the mean across folds.
Gender classification shows relatively stable performance across folds, particularly with DINOv2. 
Gender proportions also remain relatively balanced across train and test folds (Figure~\ref{fig:adience_group_distribution}).
%
%
Both encoders achieve their highest accuracy in Fold 1 and their lowest in Fold 5.
Age estimation exhibits slightly greater variation, mainly due to a drop in performance in Fold 2. 
As before, age accuracy is highest in Fold 1. 
Interestingly, the accuracy trends across folds are highly consistent between CLIP and DINOv2, suggesting that fold-specific characteristics influence performance regardless of the encoder. 

\begin{table}[b]
\centering
\caption{Age-group accuracy (\%) 
for LinearSVC classification. 
Results are reported as mean accuracy and standard deviation
over the five predefined test folds.
%
Macro denotes the mean of per-class accuracies, while Overall denotes the accuracy across all test images (shown in Table~\ref{tab:results_all_methods}).
Numbers in parentheses indicate the rank of each age group per feature extractor.
Bold indicates the best feature extractor per age group.}
\label{tab:age_perclass}
\small
\begin{tabular}{lclcl}

\multicolumn{1}{c}{\textbf{Age}} & \multicolumn{4}{c}{\textbf{Embedding}} \\
\cline{2-5}

\multicolumn{1}{c}{\textbf{group}} & \multicolumn{2}{c}{CLIP} & \multicolumn{2}{c}{DINOv2} \\
\hline 
0-2   & 51.42 $\pm$ 28.19 & (2) & \textbf{70.54} $\pm$ 17.21 & (1) \\
4-6   & 48.22 $\pm$ 9.83  & (3) & \textbf{53.48} $\pm$ 8.64 & (3) \\
8-13  & 31.10 $\pm$ 7.86  & (5) & \textbf{41.78} $\pm$ 9.00 & (4) \\
15-20 & 8.56 $\pm$ 3.60   & (7) & \textbf{12.88} $\pm$ 4.89 & (7) \\
25-32 & \textbf{74.42} $\pm$ 2.92  & (1) & 63.50 $\pm$ 3.48 & (2) \\
38-43 & 23.98 $\pm$ 6.32  & (6) & \textbf{25.32} $\pm$ 3.31 & (6) \\
48-53 & 2.50 $\pm$ 2.80   & (8) & \textbf{12.58} $\pm$ 1.96 & (8) \\
60-99 & \textbf{32.24} $\pm$ 6.40  & (4) & 31.58 $\pm$ 6.84 & (5) \\
\hline 
\textbf{Macro}   & 34.05 $\pm$ 4.72 &  & \textbf{38.96} $\pm$ 1.27 &  \\
\textbf{Overall} & 42.32 $\pm$ 5.79 &  & \textbf{43.04} $\pm$ 4.29 &  \\
\hline 
\end{tabular}
\end{table}

\begin{figure*}[!t]
\centering
\includegraphics[width=0.99\textwidth]{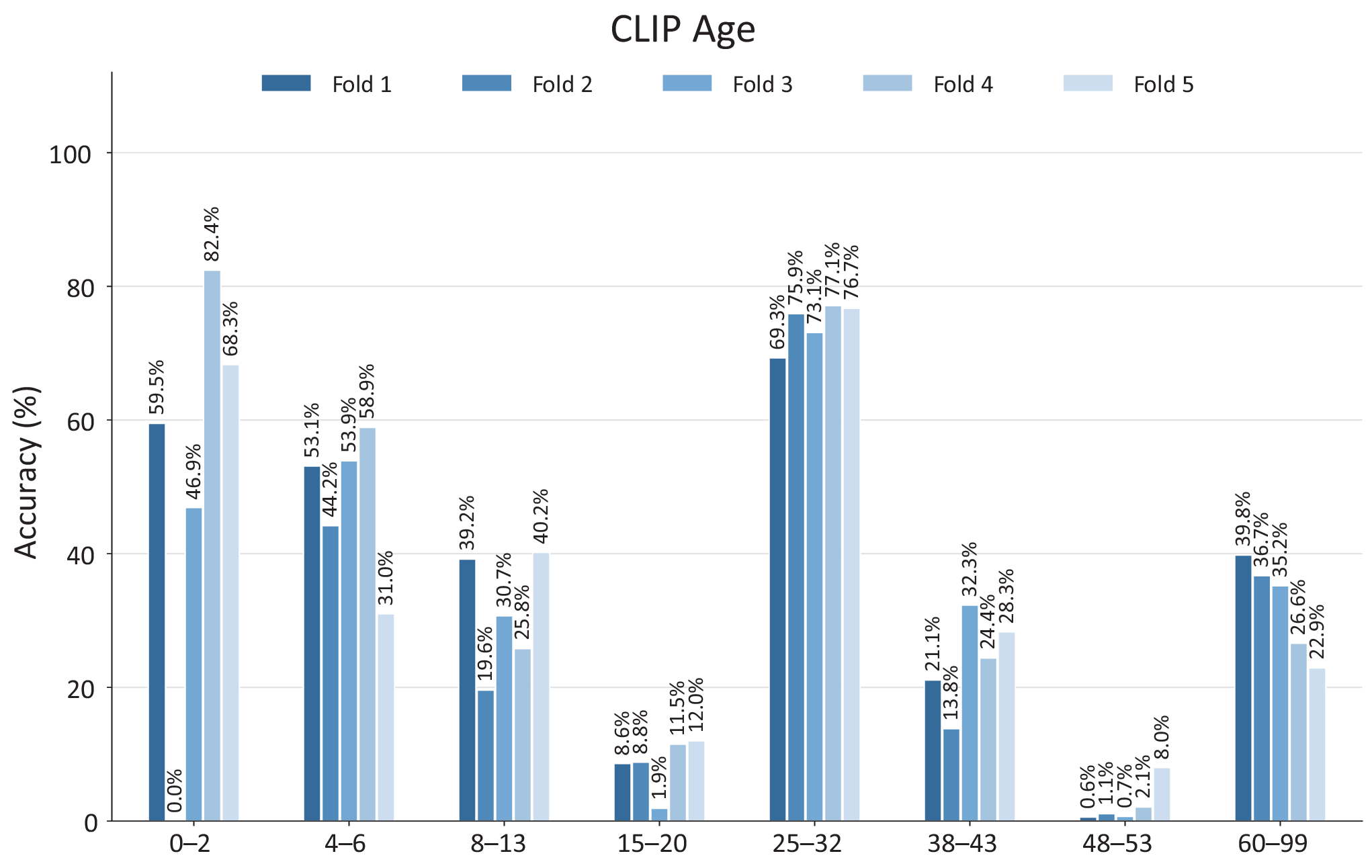}%
\vspace{7mm}
\includegraphics[width=0.99\textwidth]{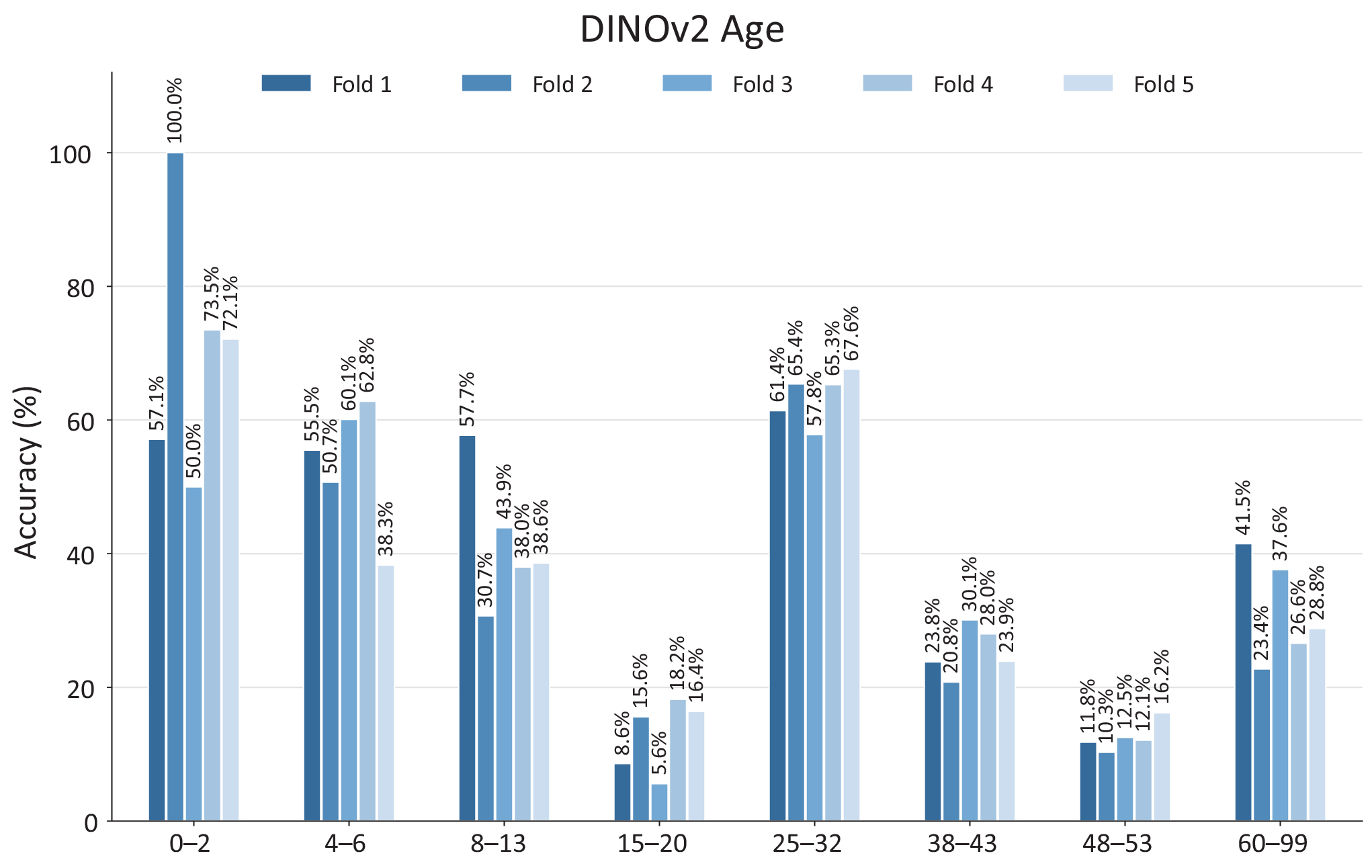}%
\caption{Per-class age accuracy for LinearSVC classification across the
five predefined folds. 
}
\label{fig:fold_accuracies_age_groups}
\end{figure*}

\begin{table*}[!t]
\centering
\caption{Age-group confusion matrices for LinearSVC classification using CLIP and DINOv2 embeddings (Fold 1). Rows indicate true classes and columns predicted classes. 
Acc. and 1-off Acc. indicate exact and one-off per-class accuracy, respectively.
Bold indicates the best feature extractor per age group.
}
\label{tab:cm_clip_dino}
\small
\setlength{\tabcolsep}{5pt}
\begin{tabular}{l|rrrrrrrr|rr}

\multicolumn{11}{c}{\textbf{CLIP AGE}} \\

\hline
\textbf{True / Pred.} & 0-2 & 4-6 & 8-13 & 15-20 &
25-32 & 38-43 & 48-53 & 60-99 &
\textbf{Acc. (\%)} & \textbf{1-off (\%)} \\
\hline
0-2   & 464 & 261 & 40  & 8   & 6    & 0   & 0 & 1  & \textbf{59.5} & 92.9 \\
4-6   & 118 & 378 & 141 & 17  & 35   & 16  & 0 & 7  & 53.1 & 89.5 \\
8-13  & 0   & 79  & 127 & 39  & 76   & 2   & 0 & 1  & 39.2 & 75.6 \\
15-20 & 1   & 13  & 20  & 19  & 153  & 11  & 1 & 2  & \textbf{8.6}  & \textbf{87.3} \\
25-32 & 9   & 34  & 209 & 191 & 1557 & 196 & 5 & 47 & \textbf{69.3} & \textbf{86.5} \\
38-43 & 0   & 10  & 85  & 36  & 467  & 169 & 1 & 34 & 21.1 & \textbf{79.4} \\
48-53 & 2   & 3   & 20  & 21  & 112  & 102 & 2 & 60 & 0.6  & 50.9 \\
60-99 & 0   & 4   & 10  & 10  & 35   & 45  & 2 & 70 & 39.8 & 40.9 \\
\hline

\multicolumn{9}{r}{\textbf{Macro-average accuracy}} & 36.39 & 75.38 \\

\multicolumn{9}{r}{\textbf{Overall accuracy}} & \textbf{49.89} & 82.66 \\
\cline{7-11}

\end{tabular}

\begin{tabular}{l|rrrrrrrr|rr}

\multicolumn{11}{c}{\textbf{}} \\
\multicolumn{11}{c}{\textbf{DINOv2 AGE}} \\

\hline
\textbf{True / Pred.} & 0-2 & 4-6 & 8-13 & 15-20 &
25-32 & 38-43 & 48-53 & 60-99 &
\textbf{Acc. (\%)} & \textbf{1-off (\%)} \\
\hline
0-2   & 445 & 301 & 23  & 2   & 4    & 2   & 1  & 2  & 57.1 & \textbf{95.6} \\
4-6   & 127 & 395 & 126 & 20  & 26   & 5   & 3  & 10 & \textbf{55.5} & \textbf{91.0} \\
8-13  & 2   & 58  & 187 & 34  & 35   & 3   & 1  & 4  & \textbf{57.7} & \textbf{86.1} \\
15-20 & 0   & 4   & 30  & 19  & 141  & 20  & 4  & 2  & \textbf{8.6}  & 86.4 \\
25-32 & 14  & 47  & 175 & 207 & 1381 & 328 & 51 & 45 & 61.4 & 85.2 \\
38-43 & 1   & 7   & 68  & 47  & 387  & 191 & 41 & 60 & \textbf{23.8} & 77.2 \\
48-53 & 0   & 3   & 8   & 20  & 63   & 114 & 38 & 76 & \textbf{11.8} & \textbf{70.8} \\
60-99 & 0   & 1   & 15  & 5   & 28   & 33  & 21 & 73 & \textbf{41.5} & \textbf{53.4} \\
\hline

\multicolumn{9}{r}{\textbf{Macro-average accuracy}} & \textbf{39.68} & \textbf{80.72} \\

\multicolumn{9}{r}{\textbf{Overall accuracy}} & 48.87 & \textbf{84.53} \\
\cline{7-11}

\end{tabular}

\end{table*}

The particularly low age accuracy in Fold 2 may be partly related to differences between its training and test age distributions.
The 25-32 group, which is the largest in the training set (31.3\%), represents only 20.0\% of the test images. In contrast, the combined proportion of the 8-13 and 15-20 groups increases from 20.4\% in training to 41.7\% in the test set.
Conversely, the 25-32 group is over-represented in the Fold 1 test set (40.3\%, compared to 25.6\% in training), which may contribute to its higher overall accuracy, since it is also the largest group in the training set.
Since LinearSVC is trained without class weighting, larger training classes may have a greater influence on the classifier, potentially leading to better performance for these classes \cite{HeGarcia2009}.
However, the extent to which these distributional differences explain the observed variations in accuracy requires further analysis of per-class performance.

\subsection{Per-Group Accuracy}
\label{sec:results-per-group}

We now analyse the per-group age accuracy.
Table~\ref{tab:age_perclass} reports the mean accuracy and standard deviation for each age group,
whereas Figure~\ref{fig:fold_accuracies_age_groups} shows the corresponding accuracies across the five folds.
Performance varies considerably across age groups. CLIP achieves its highest accuracy for the 25-32 group (74.42\%), while DINOv2 performs best for the 0-2 group (70.54\%), followed by the 25-32 group (63.50\%).
The higher accuracy of group 25-32 is consistent with its over-representation in the training and test sets observed above.
The 15-20 and 48-53 groups are particularly challenging, with accuracies below 13\% for both encoders.

DINOv2 outperforms CLIP in six of the eight groups, with particularly large improvements in the 0-2, 8-13, and 48-53 groups.
This explains why DINOv2 achieves a higher macro accuracy (38.96\% vs 34.05\%), while their overall accuracies remain very similar (43.04\% vs 42.32\%).
However, CLIP performs considerably better for 25-32 (74.42\% vs 63.50\%), the most-represented group in the database.
For both encoders, macro accuracy is substantially lower than overall accuracy, indicating that the latter masks poor performance in several age groups.

The per-fold results of Figure~\ref{fig:fold_accuracies_age_groups} also help interpret the variations in overall accuracy observed previously.
In particular, the low accuracy of Fold 2 is consistent with its higher proportion of images from the 8-13 and 15-20 groups in the test set (41.7\% combined, compared to 9.7\% in Fold 1), which exhibit relatively low classification accuracies.
Conversely, the better-classified 25-32 group accounts for 40.3\% of Fold 1 but only 20.0\% of Fold 2.
These differences in test-set composition vs. per-group accuracy may partly explain the variations in overall accuracy.
%
%
Finally, the 0-2 group exhibits substantial variability across folds, particularly with CLIP (28.19\% of standard deviation).
This is partly influenced by the highly uneven distribution of test samples, with Fold 2 containing only two ocular images from this group, giving accuracies of 0\% for CLIP and 100\% for DINOv2. Such extreme results should therefore be interpreted with caution.


\begin{table*}[!htbp]
\centering

\caption{Summary of the best overall accuracies obtained in this paper (bold indicates the best accuracy per network and task). The table also includes results from prior work using the same database (bold indicates the highest reported accuracy for each task). Different papers may not employ exactly the same protocol, age classes, or number of images per fold, so results are not completely comparable. Our 1-off accuracy marked with (*) corresponds to only the Fold 1 of the database.}
\label{tab:accuracy-compare-soa}

\begin{adjustbox}{width=0.99\textwidth}

\begin{tabular}{|c|c||cc||cc||cc|}


\multicolumn{2}{c}{} & \multicolumn{6}{c}{\textbf{}} \\ \cline{3-8}

\multicolumn{2}{c||}{} & \multicolumn{2}{c||}{\textbf{Gender}} & \multicolumn{2}{c||}{\textbf{Age: exact}} & \multicolumn{2}{c|}{\textbf{Age: 1-off}} \\ 

\hline

\textbf{} & \textbf{} & \multicolumn{1}{c}{\textbf{}} & \multicolumn{1}{c||}{\textbf{Ocular}} & \multicolumn{1}{c}{\textbf{}} & \multicolumn{1}{c||}{\textbf{Ocular}}  & \multicolumn{1}{c}{\textbf{}} & \multicolumn{1}{c|}{\textbf{Ocular}} \\  

\textbf{Work} & \textbf{Method} & \multicolumn{1}{c}{\textbf{Ocular}} & \multicolumn{1}{c||}{\textbf{L+R}} & \multicolumn{1}{c}{\textbf{Ocular}} & \multicolumn{1}{c||}{\textbf{L+R}}  & \multicolumn{1}{c}{\textbf{Ocular}} & \multicolumn{1}{c|}{\textbf{L+R}} \\  

\hline \hline
 
This paper: CLIP & LinearSVC & 75.15 ± 2.88 & -  & 42.32 ± 5.79 & -  & 82.66 (*) &   -  \\ \hline \hline

This paper: DINOv2 & LinearSVC & 75.21 ± 1.83 & -  & 43.04 ± 4.29 & -  & \textbf{84.53} (*) &   -  \\  \hline \hline

\multicolumn{8}{c}{} \\ \hline

\cite{[Rattani17_AgeOcularIJCB]} & Light CNN & -  & -  & -  & 46.97 ± 2.9  &  - &  80.96 ± 1.09 \\ \hline  

\cite{[Bhattacharyya19scGenderFacialRegionsGA]} & compass LBP + SVM &  \textbf{84.06} &  83.27 & - & - & - & - \\ \hline 

\cite{ref4} & MobileNetv2, ResNet50 & 76.6 $\pm$ 3.3 & 78.9 $\pm$ 3.7 &   \textbf{45.9} ± 4.3 &    \textbf{48.8} ± 5.1 &   83.1 ± 3.7 &  \textbf{86.2} ± 3.1 \\ \hline

\cite{2023_GhrbanJCSSP_gender_face_eyes} & Deep Wavelet CNN  & 72.13 & \textbf{83.34} & -  & -  & -  & -  \\ \hline

\end{tabular}

\end{adjustbox}

\end{table*}

\subsection{Confusion Matrix and 1-Off Accuracy}
\label{sec:results-confusion}

Finally, we examine the age classification confusion matrices for Fold 1 (Table~\ref{tab:cm_clip_dino}), which achieves the highest overall age accuracy for both encoders.
Following \cite{ref16}, we also provide the 1-off age classification rate, in which errors of one age group are considered correct classifications.
Although exact accuracy remains below 50\%, allowing predictions within one adjacent age group (1-off accuracy) increases overall accuracy to 82.66\% for CLIP and 84.53\% for DINOv2.
This indicates that many classification errors occur between neighbouring age groups.
A clear example is the 15-20 group, which achieves only 8.6\% exact accuracy with both encoders, but approximately 87\% 1-off accuracy, since most images are assigned to the adjacent 25-32 group.
Similarly, a substantial proportion of the 38-43 images are classified as 25-32, suggesting a tendency to favour this majority class.
The 48-53 group remains particularly challenging, although its 1-off accuracy improves considerably with DINOv2 (70.8\% vs. 50.9\% for CLIP).
DINOv2 achieves a higher macro 1-off accuracy than CLIP (80.72\% vs. 75.38\%), indicating more balanced performance across age groups when adjacent predictions are accepted.

\subsection{Comparison With Previous Works}
\label{sec:results-overall}

Table~\ref{tab:accuracy-compare-soa} compares our results with previous studies using Adience.
Although Adience defines a five-fold benchmark protocol, previous studies do not always use the same image subset, predefined folds, age-group definitions, or external training data.
Thus, the results provide a contextual comparison rather than a strict ranking of methods.

Few studies have investigated age and gender estimation using the ocular region of Adience.
For gender estimation, our best result is 75.21\% using individual ocular images.
This is comparable to the 76.6\% reported by \cite{ref4}, which employs the same Adience image subset, but uses CNN features pre-trained for face recognition.
The highest reported accuracy for individual-eye gender estimation is 84.06\%, obtained by \cite{[Bhattacharyya19scGenderFacialRegionsGA]} using compass LBP features and an SVM classifier, although this study employs different image subsets and experimental protocol.
For age estimation, our best exact accuracy (43.04\%) is below the 45.9\% reported by \cite{ref4} for individual ocular images. However, our 1-off accuracy reaches 84.53\%, compared to 83.1\% in that study. This comparison should be interpreted cautiously, since our 1-off result corresponds only to Fold 1, whereas the previous result is averaged over five folds.

\section{CONCLUSIONS}
\label{sec:conclusion}

We investigated the use of frozen CLIP and DINOv2 embeddings for ocular gender and age-group estimation on the Adience database, without task-specific adaptation of the feature extractors. Four downstream classification methods were evaluated:
LinearSVC, a linear SVM trained on all available training embeddings; 
5-Shot SVM, trained using only five samples per class; 
5-Shot CS, which classifies samples by cosine similarity to class prototypes computed from five examples per class; 
and MeanVec CS, which uses class prototypes computed from the entire training set without classifier training.

LinearSVC achieved the highest accuracy for both tasks, reaching 75.15\% and 75.21\% for gender, and 42.32\% and 43.04\% for age, using CLIP and DINOv2, respectively. 
MeanVec CS performed relatively close to LinearSVC for gender, despite requiring no classifier training, but showed a considerably larger performance drop for age. 
The five-shot methods yielded substantially lower accuracies, particularly for age estimation.

Although both encoders achieved similar overall accuracies, DINOv2 outperformed CLIP in six of the eight age groups, resulting in a higher macro accuracy (38.96\% vs. 34.05\%). This highlights the importance of per-class evaluation, since overall accuracy can mask poor performance in certain age groups. 
Age accuracy also varied considerably across folds, in association with differences in their train and test class distributions. 
Furthermore, the confusion matrices revealed frequent errors between adjacent age groups, with 1-off accuracies of 82.66\% and 84.53\% for CLIP and DINOv2, respectively, although these results are only for Fold 1.

Overall, these results show that 
general-purpose foundation models provide useful representations for ocular soft-biometric classification without fine-tuning, achieving gender accuracies comparable to some specialised approaches.
However, age estimation remains considerably more challenging, particularly for certain age groups.
Age-group task is regarded in the literature as more difficult due to its higher number of classes and the influence on the apparent age of a plethora of internal and external factors related to biology, genetics, lifestyle, health, climate, environment, etc. \cite{2026_alonsoECCVws_periocular_softbio_soa}.
The reduced contextual information available in ocular images compared with full-face images may further increase the difficulty.

Future work will investigate combining CLIP and DINOv2 embeddings, since
their different performance across age groups suggests potential complementarity. 
We will also investigate domain-specific adaptation via lightweight neural classifiers trained on the embeddings or via parameter-efficient fine-tuning of the encoders using LoRA \cite{2025_OtroshiTIFS_Foundation_Models_Biometrics_Survey}. 
Further directions include evaluating additional foundation models, different ocular crop sizes, and strategies to address age-group imbalance.

\section*{\uppercase{Acknowledgements}}

This work has been carried out by M. Alibrahim as part of his Bachelor's Thesis at Halmstad University (Computer Science and Engineering).
F. A.-F. and K. H.-D. thank the
Swedish Research Council (VR) and the EU (HORIZON Europe project PopEye, Grant Agreement 101168317).
Funded by the EU. Views and opinions expressed are, however, those of the author(s) only and do not necessarily reflect those of the European Union or the European Research Executive Agency. Neither the European Union nor the granting authority can be held responsible for them.
The paper used AI tools for text correction purposes only.



\bibliographystyle{apalike}
{\small


}

\end{document}